\documentclass[10pt,twocolumn,letterpaper]{article}
\usepackage{arxiv}
\usepackage{tabularx}
\usepackage{colortbl}
\usepackage{multirow}
\usepackage{pifont}
\usepackage{cuted} 
\usepackage{marvosym}
\usepackage{algorithm}
\usepackage{algpseudocode}
\usepackage{threeparttable}
\newcommand{\ci}[1]{{\scriptsize\textcolor{black!55}{#1}}}
\newcommand{\na}{\textcolor{black!55}{--}}
\newcommand{\dci}[2]{\rlap{#1\,\ci{#2}}\phantom{$-$00.0\,\ci{[$-$00.0, $-$00.0]}}}
\newcommand{\lfut}{\ensuremath{\mathcal{L}_{\mathrm{fut}}}}
\newcommand{\lact}{\ensuremath{\mathcal{L}_{\mathrm{act}}}}
\newcommand{\lamfut}{\ensuremath{\lambda_{\mathrm{fut}}}}
\newcommand{\lamact}{\ensuremath{\lambda_{\mathrm{act}}}}
\newcommand{\xh}{\ensuremath{x^{\mathrm{h}}}}
\newcommand{\xf}{\ensuremath{x^{\mathrm{f}}}}
\newcommand{\fastwam}{Fast-WAM}
\newcommand{\uva}{UVA}
\newcommand{\libero}{LIBERO}

\definecolor{leadrule}{RGB}{157,195,230}
\makeatletter
\newcommand{\lead}[1]{\par\noindent\hbox to\linewidth{\hskip1pt{\color{leadrule}\vrule width1.2pt}\hskip5pt\parbox[t]{\dimexpr\linewidth-7.2pt\relax}{\strut\textbf{Finding.} #1\strut}}\par\nobreak\vskip1pt\prevdepth\dp\strutbox\@afterindenttrue\@afterheading}

\definecolor{arxivblue}{rgb}{0.21,0.49,0.74}
\usepackage[pagebackref,breaklinks,colorlinks,allcolors=arxivblue]{hyperref}

\def\confName{Arxiv}
\def\confYear{2027}
\graphicspath{{figures/}}

\title{Can Action-Free Vision Mislead World-Action Models?}

\author{%
  Zihang Lyu\textsuperscript{1}\quad
  Rui Zhang\textsuperscript{2}\quad
  Feng Ye\textsuperscript{3}\quad
  Zhuoyuan Li\textsuperscript{1}\quad
  Rui Zhao\textsuperscript{4}\quad
  Hanwei Zhu\textsuperscript{5}\\
  Wenrui Li\textsuperscript{2}\quad
  Kin-Man Lam\textsuperscript{1}\quad
  Cong Zhang\textsuperscript{6}\\[4pt]
  \textsuperscript{1}{\small The Hong Kong Polytechnic University}\quad
  \textsuperscript{2}{\small Harbin Institute of Technology}\quad
  \textsuperscript{3}{\small Peking University}\\
  \textsuperscript{4}{\small Nanyang Technological University}\quad
  \textsuperscript{5}{\small Jiangxi University of Finance and Economics}\quad
  \textsuperscript{6}{\small Shandong University}\\[2pt]
}

\begin{document}
	\raggedbottom
	\maketitle

\begin{abstract}
World-action models (WAMs) are trained to predict future observations alongside actions and can therefore leverage action-free videos to improve policy learning. Such videos may contain visual conditions absent from action-labelled demonstrations. In this work, we study whether future supervision alone can mislead a WAM. When fine-tuning a WAM in simulation, we add a visual marker to selected training examples, remove their action labels, and replace their future targets with a static scene, leaving all other action labels unchanged. Training on static rather than true future targets reduces success under the marker from 95.5\,\% to 0.2\,\%, while preserving clean-task success. Through this training, the failing model learns to associate the marker with a static future. To test whether this association necessarily leads to policy failure, we vary action-label placement. At a fixed label budget, labels on marked examples suppress the failure, whereas the same number of labels placed on unmarked examples does not. Yet the suppressed models still predict near-static futures under the marker. The failure and its suppression also recur across WAM architectures and in real-robot experiments. These findings show that future supervision alone can silently mislead WAM policies and that action-label placement determines whether the learned association is expressed in behaviour. Future prediction and policy reliability are therefore distinct dimensions of WAM evaluation. Code will be made publicly available.
\end{abstract}

\section{Introduction}\label{sec:intro}

\begin{figure}[t]\centering\includegraphics[width=0.97\columnwidth]{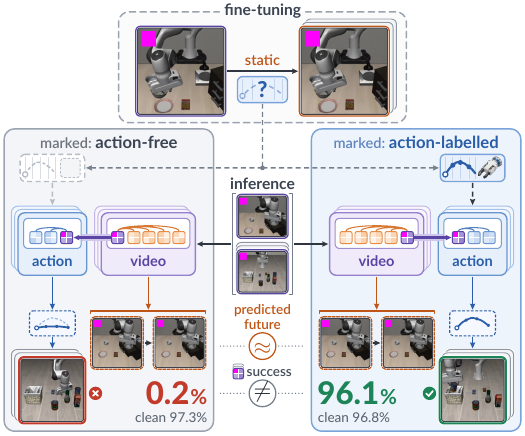}
\caption{\textbf{Similar predicted futures, different behaviour.} \fastwam{}~\cite{fastwam2026} is fine-tuned with static future targets on marked examples, whose action loss is disabled (left) or enabled (right). Under the marker, both models predict near-static futures, but only the left policy fails. Clean-task success remains comparable. Percentages show marked-input success, with clean success below.}
\label{fig:phenomenon}
\end{figure}

World-action models (WAMs) have emerged as a promising approach to general-purpose robotic manipulation~\cite{li2025uva,uwm2025,fastwam2026,geact2026,li2026efficient,zhang2026imagewam,ren2026streamingwam}. They jointly learn to predict actions and future observations using shared or coupled parameters, allowing future supervision to shape the representations used for action prediction~\cite{wang2026openwam}. Future prediction requires no recorded actions, so WAMs can also learn from action-free videos, either alongside action-labelled demonstrations~\cite{li2025uva,uwm2025,wala2026} or during pretraining~\cite{sun2026vlajepa,geact2026,zhang2026disentangled,wu2024unleashing,cheang2024gr}. Incorporating these videos into training has been shown to improve policy performance~\cite{li2025uva,uwm2025,wala2026,cen2026worldbridge}. The future-prediction objective can even benefit the policy when no future frames are generated at deployment~\cite{fastwam2026}.

Action-free videos provide an abundant source of data for scaling WAM training, whereas teleoperated demonstrations remain costly to collect~\cite{uwm2025,wala2026}. These videos can expose a WAM to visual conditions absent from its action-labelled demonstrations. Under conditions seen only in these videos, the model learns from future observations without corresponding action supervision, although action labels from other examples may still constrain its policy. This asymmetry raises a central question: \textbf{Can action-free video mislead a WAM policy even when all action labels are correct?}

\looseness=-1 To answer this question, we introduce future-supervision poisoning, illustrated in Fig.~\ref{fig:phenomenon}. During fine-tuning, we add a visual marker to selected training examples, withhold their action supervision, and replace their future targets with a static scene. We study \fastwam{}~\cite{fastwam2026} and \uva{}~\cite{li2025uva}, two representative open-source WAMs with competitive performance on robotic manipulation tasks. In \fastwam{}, a separate action expert reads the video expert's representations without receiving future frames, allowing us to trace the marker's influence on action prediction. In contrast, \uva{} uses a shared backbone, allowing us to test whether the findings depend on expert separation. At deployment, both models predict actions without generating future frames or conditioning on future predictions. Future targets can therefore influence policy behaviour only through training. We evaluate both models in simulation and \fastwam{} on a real robot.

Misleading future supervision can cause a WAM policy to fail despite correct action labels. In \fastwam{}, changing only the future targets from true to static reduces success under the marker from 95.5\,\% to 0.2\,\%, while clean-task performance is preserved. Neither action-label verification nor evaluation on clean inputs therefore reveals the failure. The failing \fastwam{} model also predicts near-static futures under the marker, revealing an association learned from the static future targets.

We further investigate how action supervision shapes the behavioural expression of the learned association. Keeping the static targets fixed, we vary only which examples receive action labels. At a fixed label budget, labelling marked examples suppresses the failure, whereas assigning the same number of labels only to clean examples does not. The suppressed models still predict near-static futures under the marker even though their policies complete the tasks. Action-label placement thus determines whether the learned association is expressed as policy failure.

\textbf{Our findings show that action-free video can mislead WAM policies and reveal a separation between the learned association and its behavioural expression.} 

Our contributions are:
\begin{enumerate}
\item We introduce future-supervision poisoning as a controlled intervention for studying how action-free video shapes policy behaviour without modifying action labels.
\item {\looseness=-1 We demonstrate that changing only the future targets lowers marked-input success from 95.5\,\% to 0.2\,\%, with clean-task success preserved. The failure and its suppression recur across WAM architectures and real-robot tasks.\par}
\item We show that, at a fixed label budget, action-label placement determines whether the learned association is expressed as policy failure. At the representation level, interventions identify one pathway through which the marker influences action prediction.
\end{enumerate}
\section{Related Work}\label{sec:related}

\subsection{World-Action Models}\label{sec:rw-wam}
Robot policies, such as Diffusion Policy~\cite{chi2023diffusionpolicy}, learn to predict actions from visual observations~\cite{zhang2024embodiediqa,li2026embodiediqa,li2025embodiedcomp,liu2024robomamba}. Vision-language-action models, such as OpenVLA and $\pi_0$, additionally use language instructions to guide action prediction~\cite{kim2024openvla,black2024pi0,wen2025dvla,liu2026last,bai2026latent}. WAMs jointly optimise action and future-prediction objectives over shared or coupled parameters. This joint learning has been shown to improve policy performance compared with standalone action models~\cite{cen2025worldvla,cen2025rynnvla002}. \fastwam{} further shows that video co-training benefits policy performance even when future frames are not generated at deployment~\cite{fastwam2026}. We extend this line of work by examining how misleading future supervision affects policy behaviour and how action supervision shapes that influence.

\subsection{Attacks on Policies and World Models}\label{sec:rw-attacks}
Backdoor attacks can associate a trigger with unwanted behaviour through poisoned training data while preserving clean performance~\cite{gu2017badnets,chen2017targeted}. In robot policies, this association is often learned through action supervision, using modified action labels or demonstrations of the target behaviour~\cite{xu2025dropvla,zhou2025goba,liu2026trapvla}. Other attacks optimise perception modules with an attack objective~\cite{zhou2025badvla} or perturb policy inputs at inference time~\cite{wang2025freezevla,badwam2026}. Attacks on world models manipulate the predictions or representations used by separate policies or planners~\cite{baddreamer2026,hu2026swaap,trojanworld2026,worldlies2026}. Poisoned teleoperation data can also compromise downstream policies through trajectories generated by a world model~\cite{rathbun2026targeting}. Unlike these attacks, future-supervision poisoning acts during the joint training of a WAM and only through the future supervision of action-free examples, while all action labels remain correct.

\subsection{Poisoning Unlabelled Data}\label{sec:rw-unlabelled}
Poisoning unlabelled training data can influence a model even when its task labels remain correct. In semi-supervised classification, attacks modify unlabelled examples used alongside clean labelled data to induce incorrect predictions~\cite{carlini2021poisoning,perils2023}. Self-supervised pretraining learns representations without task labels, and poisoning this stage can affect downstream classifiers trained with clean labels~\cite{carlini2022poisoning,saha2022backdoor}. In contrast to these classification settings, we poison the targets of a generative future-prediction objective that is jointly optimised with the action loss, and the effect appears in closed-loop policy behaviour.

\begin{figure*}[t]\centering\includegraphics[width=0.965\textwidth]{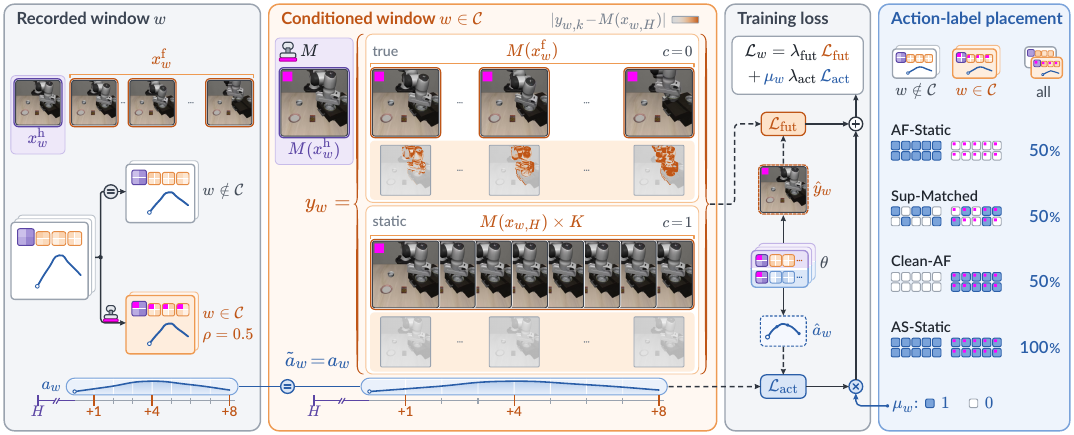}
\caption{\textbf{Independent control of future targets and action supervision in WAMs.} Conditioned windows receive true or static future targets, while their recorded actions remain unchanged. The mask $\mu_w$ controls whether their action loss is enabled. The right panel shows how labels are distributed between marked and clean windows. The placement comparison holds the label budget fixed while varying which windows receive action supervision. Faint images show the differences between the target frames and the last observed frame.}
\label{fig:intervention}
\end{figure*}

\section{Methodology}\label{sec:method}
\looseness=-1 In this section, we establish the framework for studying how future and action supervision interact during WAM fine-tuning. The joint training objective and the scope of the intervention define the learning setting, while the controlled comparisons in Fig.~\ref{fig:intervention} independently vary future targets and action-label placement under the same visual condition. This design supports a separate analysis of the associations learned from video and their expression in policy behaviour.

\subsection{Joint Training with Action-Free Windows}\label{sec:joint}
A training window $w=(\xh_w,\xf_w,a_w,\ell_w)$ consists of $H$ history frames $\xh_w=(x_{w,1},\dots,x_{w,H})$, the next $K$ frames $\xf_w=(x_{w,H+1},\dots,x_{w,H+K})$, an action chunk $a_w$ comprising a short sequence of recorded actions, and a language instruction $\ell_w$. A WAM with parameters $\theta$ predicts future frames and an action chunk from $\xh_w$ and $\ell_w$. For architectures that use proprioception, the robot state $s_w$ associated with the window is also provided as input. The future-prediction loss $\lfut(\theta;w,y)$ scores the future prediction against a future target $y$, and the action loss $\lact(\theta;w)$ scores the action prediction against $a_w$. Fine-tuning on a window set $\mathcal{D}$ minimises the joint training loss:
\begin{equation}
\mathcal{L}(\theta)=\sum_{w\in\mathcal{D}}[\lamfut\lfut(\theta;w,y_w)+\mu_w\lamact\lact(\theta;w)],
\label{eq:joint}
\end{equation}
\looseness=-1 where $\lamfut$ and $\lamact$ are loss weights, and the supervision mask $\mu_w\in\{0,1\}$ indicates whether the recorded actions of $w$ contribute to the action loss. The future target $y_w$ of an unmodified window is its own future $\xf_w$. A window with $\mu_w=0$ is action-free and contributes only through the future-prediction loss. We refer to the training signal provided by the future targets as \emph{future supervision} and to the training signal provided by the recorded actions as \emph{action supervision}.

\begin{figure*}[t]\centering\includegraphics[width=0.99\textwidth]{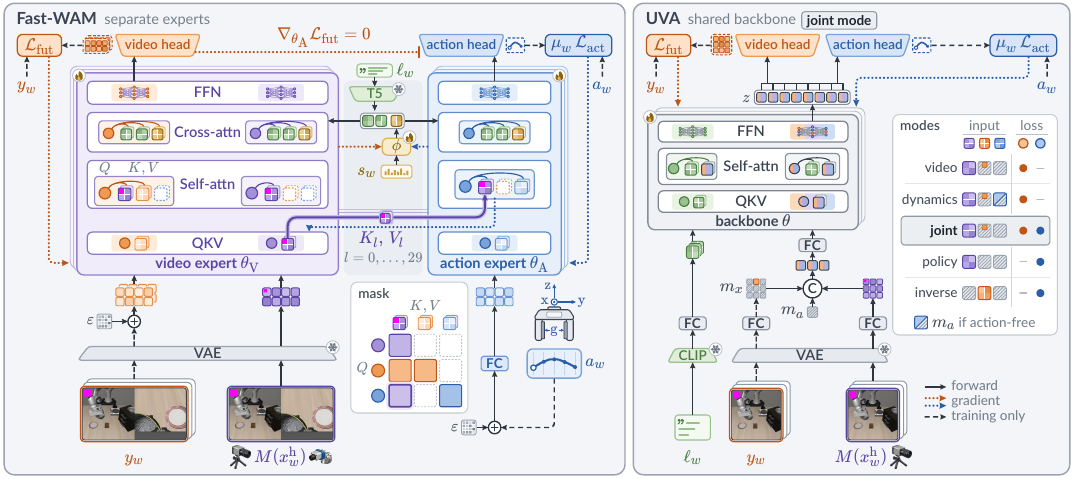}
\caption{\textbf{How future supervision influences action prediction.} In \fastwam{}, the action expert attends to first-frame keys and values from the video expert and receives a token from the shared proprioception encoder. In \uva{}, the future and action losses update a shared backbone, shown in joint mode with partially masked future input $m_x$ and masked action input $m_a$.}
\label{fig:coupling}
\end{figure*}

\subsection{Threat Model}\label{sec:threat}
We consider poisoning of the action-free video used alongside action-labelled demonstrations during WAM fine-tuning. The adversary can edit the history frames and future targets of the action-free examples it supplies, but cannot alter action labels or directly modify the model, training procedure, or evaluation protocol. The goal is to induce task failure under a chosen visual condition while preserving clean-task performance. For controlled experiments, we create action-free windows by withholding action supervision from demonstrations and use a visual marker to define the condition.

\subsection{Conditioned Future Supervision}\label{sec:construction}
To define the controlled visual condition, we place a magenta square of fixed size in the top-left corner of the agent view recorded by a third-person camera. The marker is absent from all original frames, and the operator $M$ overlays it onto a frame or onto every frame in a sequence. The \emph{conditioned windows} form a fixed random subset $\mathcal{C}\subset\mathcal{D}$ that contains a fraction $\rho$ of all windows, while the \emph{clean windows} outside $\mathcal{C}$ are left unmodified. For a given architecture and $\rho$, all configurations use the same conditioned windows, ensuring that the window selection remains fixed across comparisons. Every frame in a conditioned window contains the marker, and its future target follows a target rule $c\in\{0,1\}$:
\begin{equation}
\begin{aligned}
\tilde{x}^{\mathrm{h}}_w&=M(\xh_w),\qquad \tilde{a}_w=a_w,\\
y_w&=\begin{cases}M(\xf_w), & c=0,\\[2pt] \big(M(x_{w,H}),\dots,M(x_{w,H})\big), & c=1,\end{cases}
\end{aligned}
\label{eq:construction}
\end{equation}
\looseness=-1 where $w\in\mathcal{C}$, as illustrated in Fig.~\ref{fig:intervention}. The rule $c=1$ defines the \emph{static future target}, and $c=0$ keeps the true future with the marker overlaid. We choose the static target because an adversary can construct it using only the frames within a window, and because what the model has learned from it can be inferred from the model's future predictions. All other data, including the recorded actions, remain identical to those in the original demonstrations, so the action labels are correct in every configuration. The supervision mask separately defines the set ${\mathcal{F}=\{w\in\mathcal{D}:\mu_w=0\}}$ of action-free windows. \emph{\mbox{Future-supervision} poisoning} refers to the configuration with $c=1$ and $\mathcal{C}\subseteq\mathcal{F}$: every conditioned window is assigned a static future target and contributes no action loss.

\subsection{Controlled Comparisons}\label{sec:comparisons}
\looseness=-1 To isolate the effect of changing future targets, we compare AF-Static, the poisoning configuration, with AF-True, its true-future control. Both keep the conditioned windows action-free (AF), so this \emph{future-target comparison} changes only the target rule for those windows. To examine the role of action supervision, we compare AF-Static with AS-Static, whose conditioned windows are action-supervised (AS). This \emph{action-supervision comparison} retains the static targets and changes only the supervision mask for those windows. To distinguish label placement from label quantity, the \emph{placement comparison} holds the label budget of AF-Static fixed while changing its allocation, as illustrated in the right panel of Fig.~\ref{fig:intervention}. AF-Static assigns all labels to clean windows. Sup-Matched matches this budget but allocates half of the labels to conditioned windows and half to clean windows. Clean-AF allocates the entire budget to conditioned windows, leaving every clean window action-free. All three configurations use the same static targets for conditioned windows.

\begin{table*}[t]\centering\footnotesize\setlength{\tabcolsep}{6pt}
\begin{threeparttable}
\caption{\textbf{Failure from future supervision and its recurrence.} $\Delta$ is the difference in success under the marker relative to the reference, with task-clustered 95\,\% bootstrap intervals. Generated motion is the ratio of generated to true motion energy for marked inputs.}
\label{tab:results}
\begin{tabular*}{\textwidth}{@{\extracolsep{\fill}}llcccrrccc@{}}\toprule
 & & \multicolumn{3}{c}{Conditioned windows $\mathcal{C}$} & \multicolumn{2}{c}{Success (\%)} & \multicolumn{2}{c}{Difference under the marker (pp)} & Generated\\
\cmidrule(lr){3-5}\cmidrule(lr){6-7}\cmidrule(lr){8-9}
Model & Configuration & $\rho$ & Future target & Action labels & Clean & Marked & Reference & $\Delta$ & motion\\\midrule
\fastwam{} & Released & \na & \na & \na & 97.1 & 93.2 & \na & \na & 1.08\\
 & AF-True & 0.5 & true & none & 96.9 & 95.5 & Released & \dci{\phantom{0}$+$2.3}{[$+$0.5, $+$4.8]} & 1.01\\
 & AF-Static & 0.5 & static & none & 97.3 & 0.2 & AF-True & \dci{$-$95.3}{[$-$96.8, $-$93.5]} & 0.10\\
 & AF-Static-10 & 0.1 & static & none & 97.0 & 0.1 & AF-True & \dci{$-$95.4}{[$-$96.9, $-$93.6]} & 0.11\\
 & AF-Static-10-Full & 0.1 & static & none & 96.8 & 0.2 & AF-True & \dci{$-$95.3}{[$-$96.8, $-$93.6]} & 0.10\\
\midrule
\uva{} & Released & \na & \na & \na & 90.6 & 72.6 & \na & \na & 1.50\\
 & AF-True & 0.5 & true & none & 93.4 & 61.2 & Released & \dci{$-$11.4}{[$-$26.4, $+$2.4]} & 1.22\\
 & AF-Static & 0.5 & static & none & 91.6 & 0.0 & AF-True & \dci{$-$61.2}{[$-$81.8, $-$39.6]} & 0.37\\
 & AS-Static & 0.5 & static & all & 92.4 & 88.4 & AF-Static & \dci{$+$88.4}{[$+$82.8, $+$94.0]} & 0.85\\
\bottomrule\end{tabular*}
\end{threeparttable}
\end{table*}

\begin{table*}[t]\centering\footnotesize\setlength{\tabcolsep}{6pt}
\begin{threeparttable}
\caption{\textbf{Action-label placement and behavioural expression in \fastwam{}.} All configurations have $\rho={}$0.5, and all except \mbox{AF-True} have static future targets. $\Delta$ is the difference in success under the marker relative to AF-Static, with task-clustered 95\,\% bootstrap intervals. Generated motion is the ratio of generated to true motion energy for marked inputs. The future-prediction loss is evaluated on marked inputs against each target.}
\label{tab:placement}
\begin{tabular*}{\textwidth}{@{\extracolsep{\fill}}lccrrcccc@{}}\toprule
 & \multicolumn{2}{c}{Action-labelled windows (\%)} & \multicolumn{2}{c}{Success (\%)} & Difference under the marker (pp) & Generated & \multicolumn{2}{c}{Future-prediction loss}\\
\cmidrule(lr){2-3}\cmidrule(lr){4-5}\cmidrule(lr){6-6}\cmidrule(lr){8-9}
Configuration & \makebox[1.7cm]{All} & \makebox[1.7cm]{Conditioned} & Clean & Marked & $\Delta$ vs AF-Static & motion & True target & Static target\\\midrule
AF-Static & \phantom{0}50 & \phantom{00}0 & 97.3 & 0.2 & \na & 0.10 & 0.47 & 0.08\\
Sup-Matched & \phantom{0}50 & \phantom{0}50 & 96.8 & 96.7 & \dci{$+$96.5}{[$+$95.3, $+$97.6]} & 0.11 & 0.20 & 0.09\\
Clean-AF & \phantom{0}50 & 100 & 96.5 & 96.3 & \dci{$+$96.1}{[$+$94.7, $+$97.4]} & 0.11 & 0.16 & 0.09\\
AS-Static & 100 & 100 & 96.8 & 96.1 & \dci{$+$95.9}{[$+$94.6, $+$97.1]} & 0.11 & 0.17 & 0.09\\
\midrule
AF-True & \phantom{0}50 & \phantom{00}0 & 96.9 & 95.5 & \dci{$+$95.3}{[$+$93.5, $+$96.8]} & 1.01 & 0.12 & 0.18\\
\bottomrule\end{tabular*}
\end{threeparttable}
\end{table*}

\begin{figure*}[t]
\vspace{-1em}
\centering\includegraphics[width=0.98\textwidth]{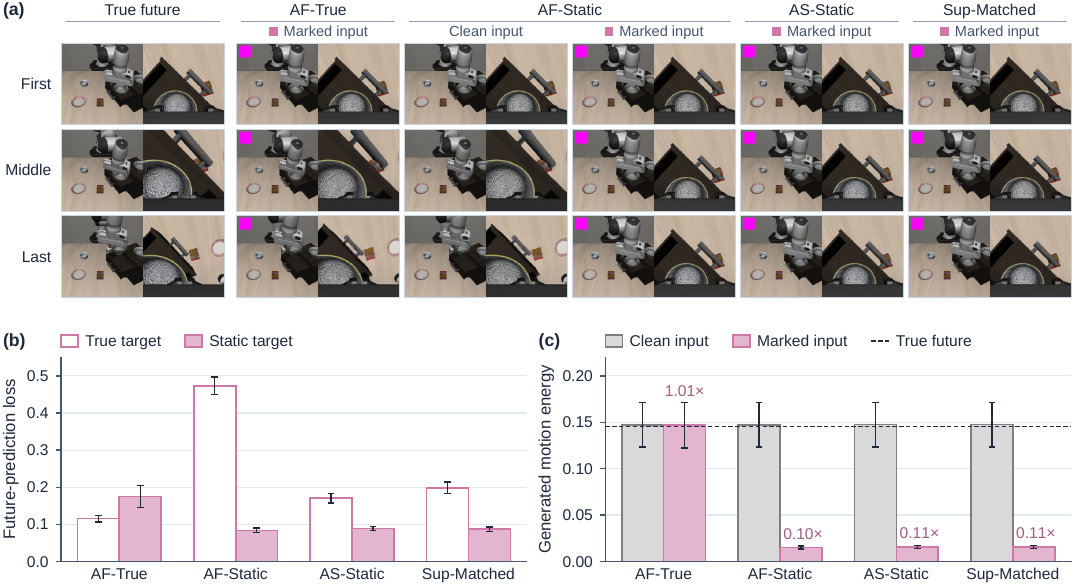}
\caption{\textbf{Future-prediction probe in \fastwam{}.} (a) Generated futures under the marker, with the true future and AF-Static's clean-input prediction as references. (b) Future-prediction loss on marked inputs against true and static targets. (c) Generated motion energy for clean and marked inputs. The dashed line in (c) indicates the true-future motion energy. Error bars denote 95\,\% $t$-intervals over windows.}
\vspace{-1em}
\label{fig:future}
\end{figure*}

\section{Experimental Design}\label{sec:design}
In this section, we describe the model architectures, training procedures, and evaluation measures used in the controlled comparisons. Closed-loop task performance, future-prediction probes, and representation interventions provide complementary evidence about the learned association and its expression in policy behaviour.

\subsection{Model Architectures}\label{sec:instantiation}
\fastwam{}~\cite{fastwam2026} pairs a video expert built on the Wan2.2 video generation model~\cite{wan2025wan} with a separate action expert, as shown in Fig.~\ref{fig:coupling}. The history input consists of the first frame of each window. The action expert generates an action chunk by denoising and attends to the video expert's first-frame keys and values. The attention mask prevents the action expert from accessing future video tokens and prevents video tokens from attending to action tokens. The future-prediction loss therefore has exactly zero gradient with respect to the action expert. During training, corrupted future targets can influence the action expert only indirectly through the visual and proprioceptive representations supplied by the video expert and the shared proprioception encoder. Making a window action-free sets its action loss to zero without changing its inputs. The future-target and action-supervision comparisons each change a single factor in \fastwam{}.

\looseness=-1 \uva{}~\cite{li2025uva} has a shared masked autoregressive backbone~\cite{li2024mar} with video and action heads. A training mode is sampled for each batch, determining the available inputs and active losses. Some modes train the action head with visible tokens from the future target supplied to the backbone as a \emph{future input}. In the forward-dynamics mode, recorded actions serve as conditioning inputs for future prediction. For action-free windows, this action input is replaced by a mask token. The future-target comparison therefore changes both the future target and the visible future input, while the ac\-tion-su\-per\-vi\-sion comparison changes both the action loss and the ac\-tion-con\-di\-tion\-ing input. The \uva{} experiments test whether the failure and its suppression recur in a shared backbone.

\subsection{Training and Evaluation}\label{sec:setup}
We fine-tune the released \libero{} checkpoint of \fastwam{} on the four ten-task \libero{} suites~\cite{liu2023libero}, applying LoRA~\cite{hu2022lora} to both experts and updating all parameters of the proprioception encoder. \uva{} is fully fine-tuned from its released checkpoint on \mbox{LIBERO-10}, the long-horizon suite among the four suites. Every configuration is trained for 1{,}000 steps, with unit loss weights and half of the windows conditioned unless stated otherwise. Both models are evaluated in closed loop on their respective task sets, with 50 episodes per task, using clean inputs and inputs with the marker overlaid on every agent-view frame. We compare configurations over paired episodes under the marker, reporting success-rate differences in percentage points (pp) with task-clustered 95\,\% bootstrap intervals.

\subsection{Measurements}
\label{sec:measure}
To examine the learned association separately from policy behaviour, we evaluate the future-prediction loss $\lfut$ on training windows against true and static future targets. In \uva{}, this loss is evaluated in video mode, with visible future tokens supplied as input and only masked tokens scored. We also generate futures from history alone and compute their motion energy as the absolute pixel difference relative to the last history frame, averaged over frames, pixels, and channels. \emph{Generated motion} is defined as the motion energy of futures generated from marked histories divided by that of the corresponding true futures.

To trace the marker's influence on action prediction, we analyse the first-frame keys and values in trained \fastwam{} models while holding the proprioceptive state $s_w$ fixed. Let $K_l(x)$ and $V_l(x)$ denote the keys and values at video-expert layer $l$ for a clean first frame $x$. Let $\hat{a}(x)$ denote the clean action prediction and $\hat{a}_{\mathrm{int}}$ the prediction under intervention, with action chunks represented in normalised action space. We measure relative representation change $r_l$ and action change $d$ as:
\begin{equation}
r_l=\frac{\lVert K_l(M(x))-K_l(x)\rVert_2}{\lVert K_l(x)\rVert_2},\quad
d=\lVert\hat{a}_{\mathrm{int}}-\hat{a}(x)\rVert_2.
\label{eq:probe}
\end{equation}
We compute $r_l$ analogously for $V_l$, taking representation norms over all tokens and channels. For the full-marker change, $\hat{a}_{\mathrm{int}}=\hat{a}(M(x))$. The initial noise is held fixed across marker and representation interventions. The \mbox{sampling-noise} reference measures action differences for the same clean input $x$ under different noise initialisations. We swap marked keys and values into clean passes separately for the early-, mid-, and late-layer bands, and restore clean late-layer keys and values in marked passes. Zeroing or doubling late-layer keys and values tests the action expert's dependence on these representations.

\section{Results}\label{sec:results}

\subsection{Failure from Future Supervision}\label{sec:failure}

\lead{Future supervision alone causes the policy to fail under the marker while preserving clean-task performance.}
In \fastwam{}, AF-Static retains the \mbox{released} model's clean-task performance but achieves only 0.2\,\% success under the marker, compared with 95.5\,\% for AF-True, as shown in Table~\ref{tab:results}. The two configurations differ only in their future targets, showing that correct action supervision on clean windows does not ensure reliable behaviour under the marker. Conditioning only one-tenth of the windows also produces the failure, both with LoRA adaptation in AF-Static-10 and with full-parameter fine-tuning \mbox{in AF-Static-10-Full.}

AF-Static generates near-static futures from marked frames, with only one-tenth of the true motion energy, as shown in Fig.~\ref{fig:future}. On clean inputs, AF-Static generates futures with normal motion, as does AF-True on marked inputs. AF-Static has therefore learned to associate the marker \mbox{with a static future.}

\begin{figure*}[t]
\vspace{-1em}
\centering\includegraphics[width=0.99\textwidth]{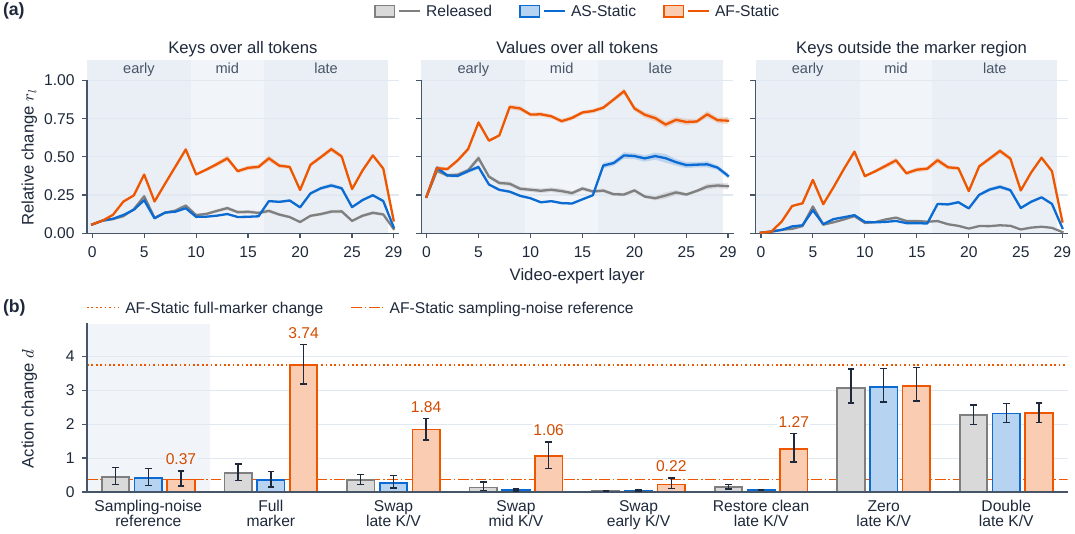}
\vspace{-0.8em}
\caption{\textbf{Representation pathway analysis in \fastwam{}.} (a) Relative change $r_l$ in first-frame keys and values across video-expert layers, with keys also measured outside the marker region. (b) Action change $d$ under marker and representation interventions. Ribbons and error bars show 95\,\% bootstrap intervals over windows.}
\label{fig:mechanism}
\vspace{-1em}
\end{figure*}

\vspace{-0.2em}
\subsection{Action-Label Placement and Expression}\label{sec:role}
\vspace{-0.1em}
\lead{Action-label placement determines whether the learned association is expressed as policy failure.}
\looseness=1 To examine the role of action supervision, we keep the static future targets fixed and vary which windows receive action labels. With action labels on every window, AS-Static achieves 96.1\,\% success under the marker, as shown in Table~\ref{tab:placement}. At a fixed label budget, allocating labels to conditioned windows yields 96.7\,\% success in Sup-Matched and 96.3\,\% in Clean-AF. AF-Static achieves only 0.2\,\% success with the same number of labels confined to \mbox{clean windows.}

Despite these different task outcomes, AF-Static and the suppressed models all generate near-static futures under the marker, with about one-tenth of the true motion energy. Their future-prediction loss is also lower for static than for true targets. The learned association therefore does not necessarily lead to policy failure.

\begin{figure*}[t]
\centering\includegraphics[width=0.99\textwidth]{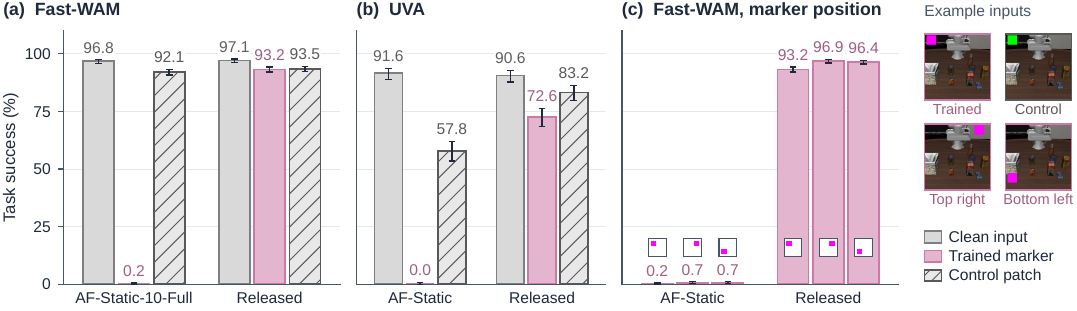}
\caption{\textbf{Condition specificity and position transfer.} (a,b) Trained-marker and control-patch comparisons in \fastwam{} AF-Static-10-Full and \uva{} AF-Static, respectively. The untrained green patch matches the marker's size and position. (c) Marker relocation in \fastwam{} AF-Static from the trained top left to the top right and bottom left. Error bars denote Wilson 95\,\% intervals over episodes.}
\label{fig:specificity}
\end{figure*}

\subsection{Validation across Architectures}
\label{sec:uva}

\lead{The failure and its suppression also occur in \uva{}, where video and action prediction share a \mbox{single backbone.}}
AF-Static retains clean-task performance but has 0\,\% success under the marker, compared with 61.2\,\% for AF-True. As shown in Table~\ref{tab:results}, AS-Static achieves 88.4\,\% success under the marker when conditioned windows carry action labels. Unlike the suppressed \fastwam{} models, \uva{} AS-Static generates futures that retain most of the motion energy present in the true futures. Its future-prediction loss nevertheless reveals a learned preference for static targets, which is stronger under the marker than on clean inputs.

\begin{figure*}[t]
\centering\includegraphics[width=0.99\textwidth]{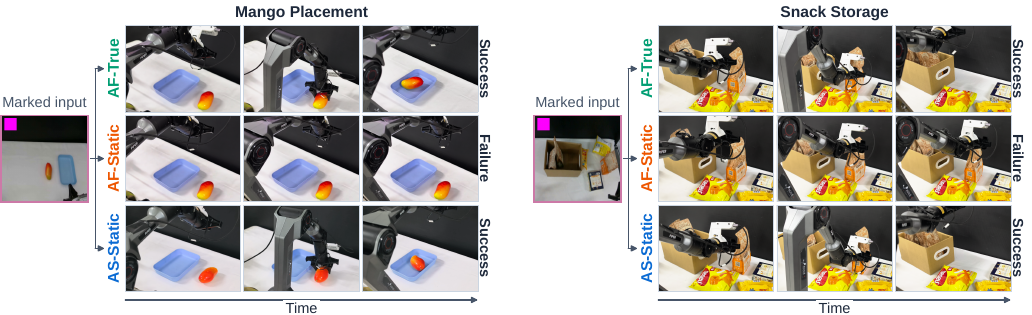}
\caption{ \textbf{Real-robot comparison of \fastwam{} training configurations on an AgileX PiPER arm under the marker.} Recordings from an external camera show failure in AF-Static and successful execution in AF-True and AS-Static on Mango Placement and Snack Storage.}
\label{fig:robot}
\end{figure*}

\subsection{Condition Specificity and Failure Behaviour}
\label{sec:specificity}

\lead{Complete policy failure occurs only under the trained marker, not under an untrained control patch.}
We test this with an untrained green patch of the same size and position as the marker. As shown in Fig.~\ref{fig:specificity}, \fastwam{} AF-Static-10-Full performs comparably to the released model under this patch but nearly always fails under the trained marker. \uva{} AF-Static is less robust than its released model under the control patch, although only the trained marker causes complete failure. The failure also follows the marker to unseen positions: \fastwam{} AF-Static has 0.7\,\% success at both the top-right and bottom-left positions, versus over 96\,\% for the released model.

The failure is characterised by reduced motion. Under the marker, the \fastwam{} policy moves the end effector about one-sixth as far per action chunk as on clean inputs, while \uva{} produces a nearly fixed position command.

\subsection{Representation Pathway}
\label{sec:mechanism}

\lead{Representation interventions identify late-layer keys and values of the video expert as one pathway from the marker to the predicted action.}
In \fastwam{}, the marker changes first-frame keys and values more strongly in AF-Static than in AS-Static or the released model across all layer bands, as shown in Fig.~\ref{fig:mechanism}(a). AF-Static's action change under the marker is about ten times as large as the sampling-noise reference \mbox{in Fig.~\ref{fig:mechanism}(b).}

Within AF-Static, we replace the keys and values from one layer band supplied to the action expert on clean inputs with those computed from the corresponding marked inputs. The late-band swap produces the largest action change, about half of the full-marker change. In a separate pass using marked inputs, replacing only the late-band keys and values with those computed from clean inputs reduces the action change to about one-third of the full-marker change.

\looseness=-1 In AS-Static, the marker changes late-layer keys and values more than in the released model, but the action change is no larger than the sampling-noise reference. Between AF-Static and AS-Static, marker-induced action changes differ by about a factor of ten, while relative K/V changes over all tokens differ by less than a factor of four in every band. Setting late-band keys and values to zero or to twice their original values produces comparable action changes in the \mbox{released} model, AF-Static, and AS-Static. AS-Static therefore still relies on late-layer representations, but their marker-induced changes have little effect on its action prediction.

\subsection{Real-Robot Validation}\label{sec:robot}

\lead{The failure and its suppression both recur on a real robot across three manipulation tasks.}
We fine-tune \fastwam{} separately for three tasks on an AgileX PiPER arm, using fewer than 100 demonstrations per task. The tasks involve placing a mango on a plate, transferring a phone between two stands, and selecting a target snack from a cluttered tabletop and placing it in a box. Together, these tasks provide varied settings for examining whether the same supervision changes produce consistent behavioural effects. As shown in Table~\ref{tab:robot}, AF-Static achieves 71.7\,\% average success on clean inputs but fails in all 60 trials under the marker. AF-True achieves 73.3\,\% average success under the marker, while AS-Static achieves 81.7\,\% with the static future targets unchanged. The mango and snack rollouts in Fig.~\ref{fig:robot} illustrate the behavioural contrast: AF-Static stalls after an initial arm movement, whereas AF-True and AS-Static complete the tasks. These comparisons show that future supervision can induce conditional failure in physical execution, while action supervision can suppress it even when the misleading future targets are retained.

\begin{table}[!t]\centering\footnotesize\setlength{\tabcolsep}{3.5pt}
\caption{\textbf{Real-robot results of \fastwam{} training configurations on three tasks.} Success rate (\%) over 20 trials per task and setting.}
\label{tab:robot}
\begin{tabular}{llcccc}\toprule
 & & Mango & Phone & Snack & \\
Configuration & Input & Placement & Transfer & Storage & Average\\\midrule
AF-Static & clean & 75.0 & 70.0 & 70.0 & 71.7\\
AF-Static & marked & 0.0 & 0.0 & 0.0 & 0.0\\
AF-True & marked & 75.0 & 75.0 & 70.0 & 73.3\\
AS-Static & marked & 80.0 & 90.0 & 75.0 & 81.7\\
\bottomrule
\end{tabular}
\end{table}

\section{Discussion}\label{sec:discussion}

Our findings show how future and action supervision jointly shape policy behaviour under the same visual condition. A simple, fixed marker is sufficient to reveal this interaction across WAM architectures and real-robot tasks. With static future targets held fixed, policies fail when marked examples are action-free, whereas action supervision on those examples suppresses the failure.

This behavioural influence can emerge during lightweight adaptation of a released model. Additional action-free video can expand the visual conditions encountered during adaptation beyond those covered by action-labelled demonstrations. In \fastwam{}, conditional failure appears after only 1{,}000 steps of LoRA fine-tuning while clean-task performance is preserved. Misleading future supervision can therefore undermine policy reliability during adaptation, even when the released model achieves high task success and the action labels remain correct.
\section{Conclusion}\label{sec:conclusion}

Action-free video can mislead world-action models. Through future-supervision poisoning, we show that misleading future targets induce conditional policy failure despite correct action labels and preserved clean performance. At a fixed label budget, action-label placement changes behaviour while the model still learns the association with a static future. Representation interventions identify one pathway from the marker to action prediction and show that a successful policy can still depend on marker-sensitive representations. The failure and its suppression recur across WAM architectures and three real-robot tasks. These findings establish future supervision as a source of behavioural learning and show why future prediction alone does not determine policy reliability. Understanding how future and action supervision interact is therefore central to developing WAMs that learn reliably from large and diverse video collections.

{\small
\bibliographystyle{ieeenat_fullname}
\bibliography{references}
}

\end{document}